\documentclass[a4paper]{esannV2}
\usepackage[a4paper,pass]{geometry}
\usepackage{graphicx}
\usepackage[utf8]{inputenc}
\usepackage{amssymb,amsmath,array}
\usepackage{booktabs}

\newcommand{\IM}{\mathrm{IM}}

\begin{document}
\title{TRIAGE: Deciding Where to Act under Distribution Shift without Target Labels in Wearable Activity Recognition}

\author{Yang Liu$^1$, YuXiang Liu$^1$ and Xin Xu$^2$
\vspace{.3cm}\\
1- San Francisco State University - San Francisco, CA - USA
\vspace{.1cm}\\
2- University of Pennsylvania - Philadelphia, PA - USA
}

\maketitle

\begin{abstract}
Wearable activity recognition models degrade when deployed on a new device or body position. Shift detectors reveal which input components have changed, but not which changes harm the model, so suppressing the most shifted components can discard useful information. We propose TRIAGE, a framework that decides without target labels which spectral input components to suppress before a frozen classifier. A risk decomposition shows that a suppression helps only if it removes more shift penalty than source information; TRIAGE approximates the former with a target information-maximisation score, estimates the latter on source validation data, and selects components greedily or abstains. Across three datasets and 14 cross-device and cross-position transfers, TRIAGE raises macro-F1 by 11.8 points without updating any parameter, loses over 0.5 points in 2 of 42 runs vs.\ 8 for shift-based selection, reaches a mean gain similar to test-time adaptation with Tent and adds 4.3 points on top of it. Nearly all of its gain stems from accelerometer DC (gravity, sensor offset).
\end{abstract}

\section{Introduction}

Wearable human activity recognition (HAR) models often degrade when deployed on a new device, whose sensors differ in sampling, noise, calibration and mounting~\cite{stisen2015}, or at another body position, where gravity projects onto other sensor axes~\cite{altun2010,sztyler2016}. Shift detectors test whether and where the input distribution has changed~\cite{rabanser2019,ginsberg2023} and explanations describe how~\cite{kulinski2023}; test-time adaptation (TTA) updates the model on unlabelled target data~\cite{li2018adabn,wang2021tent}, and orientation-invariant transforms remove sensor rotation by design~\cite{yurtman2017}.

However, none of these tells which input components should be acted upon, and they fall short in three ways. First, a detected shift need not be harmful: the classifier may ignore a strongly shifted component. Second, importance can point the wrong way: relied-upon components are often costly to remove, so ``suppress what is shifted and important'' fails. Third, without target labels the benefit of an intervention cannot be measured, and blanket rules such as removing gravity everywhere discard posture information.

In this paper, we propose TRIAGE (Target-Response-Informed Abstaining Greedy Elimination), which decides without target labels which (channel, frequency band) components of the input to suppress. First, we formulate this selection as a decision problem and show with an exact risk decomposition that a suppression helps only if it removes more shift penalty than source information. Second, TRIAGE scores suppressions, selects them greedily and abstains when none helps, using only forward passes of a frozen model. Third, we evaluate TRIAGE on three datasets under a frozen protocol and analyse 552 single-component suppressions to show which components are worth removing.

\section{System Model and Problem Formulation}

\begin{figure}[t]
\centering
\includegraphics[width=0.88\textwidth]{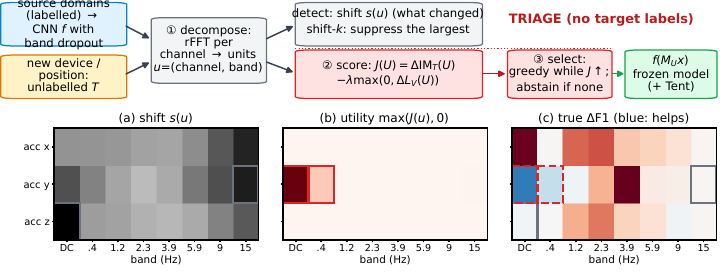}
\caption{Overview of TRIAGE (top) and an example (bottom; HHAR-3, Galaxy S+ target, seed 1). (a) Shift per unit; grey: units chosen by shift-$k$. (b) Utility; red: units selected by TRIAGE. (c) True F1 change of suppressing a single unit (analysis only); jointly, the grey units change F1 by $+0.1$, the red ones by $+8.8$.}
\label{fig:overview}
\end{figure}

\textbf{Spectral units.} A classifier $f$ is trained on labelled source domains (devices or positions); at deployment, unlabelled target windows $T$ and a small labelled source validation set $V$ are available. Each window is split per channel by the real FFT into $B$ bands: DC (window mean: gravity projection, sensor offset, slow motion) and non-uniform bands with edges at 1.2, 2.3, 3.9, 5.9, 9 and 15\,Hz up to the Nyquist frequency, i.e., $B=8$ at 50\,Hz and $B=7$ at 25\,Hz (Fig.~\ref{fig:overview}). A unit $u=(c,b)$ is band $b$ of channel $c$, and $M_U$ zeroes the bins of all units in $U$. To keep $f$ meaningful on suppressed inputs, it is trained with \emph{band dropout} (each unit suppressed with probability 0.15).

\textbf{Problem.} Let $R_D(U)=\mathbb{E}_{(x,y)\sim D}\,\ell(f(M_U x),y)$ be the cross-entropy risk on domain $D$ after suppressing $U$. Over the $CB$ units $\mathcal{U}$, we seek
\begin{equation}
\mathrm{P0}:\quad \min_{U\subseteq\mathcal{U}}\; R_T(U)\quad \text{s.t.}\quad |U|\le k_{\max}.
\end{equation}
P0 is challenging because $R_T$ requires target labels and the number of candidate sets grows combinatorially. With the \emph{shift penalty} $\Delta(U)=R_T(U)-R_S(U)$, the change of target risk decomposes exactly as
\begin{equation}
R_T(U)-R_T(\emptyset)=\underbrace{\big[\Delta(U)-\Delta(\emptyset)\big]}_{\text{change of shift penalty}}+\underbrace{\big[R_S(U)-R_S(\emptyset)\big]}_{\text{source information cost}}.
\end{equation}
Hence, a suppression lowers the target risk if and only if it removes more shift penalty than predictive information. Macro-F1 gains are assessed empirically.

\section{Proposed TRIAGE Framework}

\textbf{Harm surrogate and source cost.} The first term of (2) needs target labels, and target entropy would estimate it only under calibration, which fails under shift. As a heuristic surrogate rather than a bound, TRIAGE therefore uses the information-maximisation objective of SHOT~\cite{liang2020shot}, $\IM_T(U)=H(\bar p_T(U))-\mathbb{E}_{x\in T}H(f(M_U x))$, with $\bar p_T(U)$ the mean prediction on $T$; it rises when predictions become confident and diverse. Unlike SHOT, TRIAGE uses it only to score input interventions. The second term is estimated by the increase $\Delta L_V(U)$ of the source-validation cross-entropy, which gives the utility
\begin{equation}
J(U)=\IM_T(U)-\IM_T(\emptyset)-\lambda\max\big(0,\Delta L_V(U)\big),\qquad \lambda=1 .
\end{equation}

\textbf{Greedy selection with abstention.} Units with $J(\{u\})>0$ are visited in decreasing order and added while each addition strictly increases $J(U)$; selection stops at the first unit that does not or at $k_{\max}=\mathrm{round}(0.1\,CB)$ units, and TRIAGE abstains if none has positive utility. Selection takes 4--9\,s per task.

\section{Experimental Results}

\subsection{Experimental Setup}

We evaluate TRIAGE on three public datasets that cover both kinds of deployment change. \emph{HHAR}~\cite{stisen2015} captures device change: nine users performed six activities while carrying four phone models (50\,Hz, 128-sample windows); as one phone lacks a gyroscope, we use accelerometer and gyroscope (\emph{HHAR-6}, 48 units, two transfers) and the accelerometer only (\emph{HHAR-3}, 24 units, four transfers). \emph{DSADS}~\cite{altun2010} and \emph{RealWorld}~\cite{sztyler2016} capture position change: we transfer between left and right limbs in DSADS (8 subjects, 19 activities, 42 units) and between waist and chest and between thigh and shin in RealWorld (15 subjects, 8 activities, 48 units), four transfers each. The classifier, a three-layer 1D CNN (Adam, 30 epochs, three seeds), is trained on source users 1--5 and validated on user 6 (RealWorld: 1--10 and 11); the remaining users form the unlabelled target domain. Each transfer thus also changes the user; on HHAR, target users reach only 75--80\% macro-F1 even with the source phones (73--78\% with the target phones). All settings of TRIAGE were fixed on a separate development task (HHAR-6, S3~mini target) before any target label of the 14 evaluation transfers was inspected.

We compare TRIAGE with three groups of methods: \emph{selection rules} that suppress $k=k_{\max}$ units chosen at random, by shift (shift-$k$: source-scaled Wasserstein distance of the signed window mean for DC units and of the log band energy otherwise) or by shift weighted with reliance (mean KL change of source-validation predictions under suppression), or all units with a significant KS test on the same features (KS-all); \emph{input corrections}, namely static removal of accelerometer DC, a physics rule flipping accelerometer axes whose gravity component changes sign, and standardisation with target statistics; and the \emph{TTA} methods AdaBN and Tent, which we also apply after TRIAGE. An oracle ranking units by true individual gain is a reference, not an upper bound for joint masks. We report 95\% task-level bootstrap CIs and two-sided Wilcoxon tests.

\begin{table}[t]
\centering
\scriptsize
\setlength{\tabcolsep}{2.0pt}
\begin{tabular}{lccccccc}
\toprule
 & HHAR-6 (2) & HHAR-3 (4) & DSADS (4) & RealWorld (4) & $\Delta$ all & worst & neg.\ \\
\midrule
No suppression & 78.2 & 73.0 & 17.8 & 25.7 & $0.0$ & -- & -- \\
Random-$k$ & 75.0 & 71.6 & 20.0 & 26.1 & $-0.1$ & $-6.5$ & 40\% \\
Shift-$k$ & 74.0 & 80.0 & 38.5 & 33.7 & $+9.6$ & $-14.1$ & 19\% \\
Shift$\times$reliance-$k$ & 59.0 & 72.9 & 22.8 & 27.8 & $-0.7$ & $-29.2$ & 43\% \\
KS-all & 80.1 & 75.9 & 38.5 & 32.5 & $+8.9$ & $-11.6$ & 21\% \\
Axis reflection & 78.2 & 73.0 & 57.5 & 26.9 & $+11.7$ & $-5.5$ & 7\% \\
Target standardisation & 81.8 & 78.3 & 27.1 & 39.3 & $+8.6$ & $-3.5$ & 10\% \\
\textbf{TRIAGE (ours)} & 78.6 & 81.9 & 39.2 & 36.5 & $+11.8$ & $-6.7$ & 5\% \\
\midrule
AdaBN & 84.1 & 82.9 & 27.6 & 42.1 & $+11.1$ & $-4.5$ & 10\% \\
Tent & 82.4 & 82.2 & 31.4 & 42.3 & $+11.8$ & $-8.9$ & 5\% \\
\midrule
Shift-$k$ + Tent & 75.2 & 83.9 & 41.0 & 36.5 & $+12.4$ & $-11.3$ & 12\% \\
\textbf{TRIAGE + Tent} & 81.9 & 84.0 & 41.4 & 45.8 & $+16.2$ & $-2.2$ & 5\% \\
\midrule
Oracle-$k$ (labels) & 84.7 & 83.3 & 37.9 & 36.2 & $+12.6$ & $-3.1$ & 2\% \\
\bottomrule
\end{tabular}

\caption{Target macro-F1 (\%), mean over transfers (number in brackets) and three seeds. $\Delta$ all: mean change w.r.t.\ no suppression; worst: worst run; neg.: runs with a change below $-0.5$. Differences are computed before rounding.}
\label{tab:main}
\end{table}

\subsection{Overall Performance}

TRIAGE improves the target macro-F1 without updating any parameter and rarely harms. As shown in Table~\ref{tab:main}, it raises macro-F1 by $+11.8$ points over the 14 transfers (CI $[6.9,16.8]$, $p=0.001$), improving 12 of them, and only 2 of 42 runs lose more than 0.5 points, against 8 for shift-$k$ and 18 for shift$\times$reliance. On average, TRIAGE also exceeds selection by shift by $2.2$ points (CI $[0.3,4.2]$, Wilcoxon $p=0.07$) and by significance testing by $2.8$ (CI $[0.8,4.8]$, $p=0.04$), and both margins stay positive whichever dataset is left out. The shift-based rules fall behind, consistent with removing informative components: shift-$k$ lowers the source-validation F1 by 5.4 points, whereas TRIAGE leaves it intact ($+0.7$).

TRIAGE achieves a mean gain similar to Tent (difference CI $[-3.4,3.3]$), but the two succeed under different conditions. On DSADS, TRIAGE gains more than Tent ($+21.4$ vs.\ $+13.6$), since a reflected gravity component can be removed but not undone by re-centring or re-scaling. Undoing the reflection works even better (axis reflection, $+39.7$), but presupposes a mirror-type change and leaves the other datasets almost unchanged. On RealWorld, Tent is stronger ($+16.5$ vs.\ $+10.7$), and no suppression rule, including the oracle ($+10.5$), gains more than 11 points; on HHAR-6, a beneficial suppression exists (oracle $+6.5$) but TRIAGE misses it (Sec.~4.4). The two approaches are therefore complementary: Tent after TRIAGE gains $+4.3$ points over Tent alone (CI $[1.8,7.0]$, 11 of 14 transfers) and raises the worst run from $-8.9$ to $-2.2$, whereas shift-$k$ adds 0.6.

\subsection{Unit-Level Analysis}

\begin{figure}[t]
\centering
\includegraphics[width=0.83\textwidth]{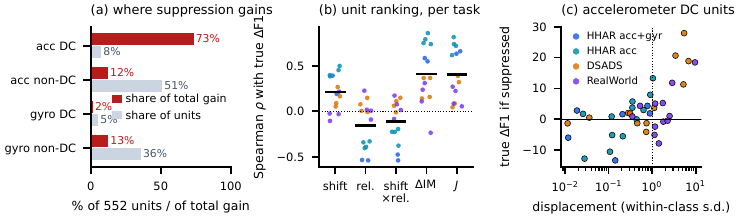}
\caption{(a) Share of units and of the summed positive single-unit gain. (b) Rank correlation of unit statistics with the true effect, per transfer. (c) True effect of suppressing accelerometer DC units vs.\ displacement of their activity means.}
\label{fig:c1}
\end{figure}

A post-hoc analysis with target labels (Fig.~\ref{fig:c1}) explains why shift is a poor guide: the gain from suppression is concentrated in few components. First, shift barely predicts the effect of a suppression (mean rank correlation $0.21$; $0.01$ on RealWorld), and reliance even has the wrong sign on HHAR ($-0.5$ to $-0.3$), because relied-upon components are costly to lose (Fig.~\ref{fig:c1}b). Second, accelerometer DC units, i.e., gravity projection and sensor offset, make up 8\% of the 552 units but account for 73\% of the summed positive single-unit gains, whereas only 12\% of the other top-20\% shifted units gain over 0.5 points (Fig.~\ref{fig:c1}a). Third, within these units shift does matter (Fig.~\ref{fig:c1}c): units whose activity means moved on average by more than one within-class standard deviation gain $+7.5$ points, the others $-0.7$. The same component can thus be the most useful or most harmful input, depending on whether it was displaced. Without target labels, $J$ ranks units better than shift on 13 of 14 transfers ($p<0.001$).

\subsection{Mechanism and Failure Analysis}

TRIAGE turns this structure into decisions: in 76\% of its runs it selects an accelerometer DC unit, and these runs gain $+15.5$ points against $-0.2$ for the others, so it acts as a selective remover of gravity components rather than a general band selector; without DC candidates, it gains only $+0.6$. In most transfers, the selected units fit the physical change. Between left and right limbs (DSADS), the $y$-axis gravity component changes sign, and TRIAGE removes it in every run; between waist and chest (RealWorld), gravity moves from the $x$ to the $y$ axis ($91$--$96^\circ$), and TRIAGE removes the $x$ or $y$ DC unit in all six runs ($+20.4$), whereas between thigh and shin gravity turns by only $33^\circ$ and the gain is $+1.1$. On HHAR, where gravity directions differ by under $6^\circ$, accelerometer offsets (up to 0.6\,m/s$^2$ apart) or the new users may be the cause. Knowing \emph{when} to remove gravity is essential: static removal of all accelerometer DC loses 0.8 points, and 12.4 on HHAR-6, where the DC also separates activities.

Post hoc, activities whose recall drops most under a linear classifier on source accelerometer DC regain the most recall under TRIAGE (mean within-task $\rho=0.32$, positive in all 12 transfers with a selected DC unit; $0.27$ controlling for the network's own recall drop) and under shift-$k$, which also removes a DC unit in these runs ($0.37$), but not under random masks ($0.06$). DC removal thus appears to repair gravity-related confusions, which do not predict which activities degrade overall ($-0.01$), consistent with the complementarity of TRIAGE and TTA.

\textbf{Failure modes.} TRIAGE fails when its score misjudges a component. On HHAR-6, suppressing the beneficial DC unit lowers the IM score in 5 of 6 runs, so the surrogate rejects a suppression that raises macro-F1. On RealWorld thigh$\to$shin, the source cost vetoes the accelerometer-$x$ DC unit, one of the two most promising, and weak units added instead cause the worst run ($-6.7$). Without the source cost ($\lambda=0$), the mean gain would be $+12.6$ and the worst run $-1.2$, again with 2 of 42 runs below $-0.5$; the source cost improves no reported target metric, but we keep the pre-specified $\lambda=1$ to avoid post-hoc tuning.

\section{Conclusion}
In this paper, we proposed TRIAGE, which decides without target labels which spectral components of a wearable sensor signal to suppress after a deployment shift. Across three datasets and 14 transfers, TRIAGE improved macro-F1 by 11.8 points without updating any parameter, harmed less often than shift-based selection and complemented Tent. The results further showed that nearly all of the benefit comes from accelerometer DC and that the score can reject beneficial suppressions. In the future, we plan to evaluate more subject splits and to let the utility choose between suppression, correction and parameter adaptation.

\begin{footnotesize}

\end{footnotesize}


\begin{thebibliography}{99}
\setlength{\itemsep}{0pt}\setlength{\parsep}{0pt}
\bibitem{stisen2015} A. Stisen et al., Smart devices are different: assessing and mitigating mobile sensing heterogeneities for activity recognition. In \emph{proc.\ of ACM SenSys}, 2015.
\bibitem{altun2010} K. Altun, B. Barshan et al., Comparative study on classifying human activities with miniature inertial and magnetic sensors, \emph{Pattern Recognition}, 43(10):3605-3620, 2010.
\bibitem{sztyler2016} T. Sztyler and H. Stuckenschmidt, On-body localization of wearable devices: an investigation of position-aware activity recognition. In \emph{proc.\ of IEEE PerCom}, 2016.
\bibitem{rabanser2019} S. Rabanser, S. G{\"u}nnemann et al., Failing loudly: an empirical study of methods for detecting dataset shift. In \emph{proc.\ of NeurIPS}, 2019.
\bibitem{ginsberg2023} T. Ginsberg et al., A learning based hypothesis test for harmful covariate shift. In \emph{proc.\ of ICLR}, 2023.
\bibitem{kulinski2023} S. Kulinski and D. Inouye, Towards explaining distribution shifts. In \emph{proc.\ of ICML}, 2023.
\bibitem{li2018adabn} Y. Li et al., Adaptive batch normalization for practical domain adaptation, \emph{Pattern Recognition}, 80:109-117, 2018.
\bibitem{wang2021tent} D. Wang et al., Tent: fully test-time adaptation by entropy minimization. In \emph{proc.\ of ICLR}, 2021.
\bibitem{yurtman2017} A. Yurtman and B. Barshan, Activity recognition invariant to sensor orientation with wearable motion sensors, \emph{Sensors}, 17(8):1838, 2017.
\bibitem{liang2020shot} J. Liang, D. Hu and J. Feng, Do we really need to access the source data? Source hypothesis transfer for unsupervised domain adaptation. In \emph{proc.\ of ICML}, 2020.
\end{thebibliography}
\end{document}